\documentclass[conference,9pt]{IEEEtran}

\usepackage{cite}
\usepackage{amsmath,amssymb,amsfonts}
\usepackage{algorithm}
\usepackage[noend]{algorithmic}
\usepackage{graphicx}
\usepackage{textcomp}
\usepackage{xcolor}
\usepackage{booktabs}
\usepackage{url}
\usepackage[hidelinks]{hyperref}

\graphicspath{{figures/}{../contents/main_pic/}{../contents/motivation_pic/}}

\newcommand{\Sat}{\textsc{Sat}}
\newcommand{\BlockOne}{\textsc{BlockOne}}
\newcommand{\Enqueue}{\textsc{Enqueue}}
\newcommand{\Certify}{\textsc{Certify}}
\newcommand{\AddLemma}{\textsc{AddLemma}}
\newcommand{\Propagate}{\textsc{Propagate}}
\newcommand{\Hset}{\mathcal{H}}
\newcommand{\Fset}{\mathcal{F}}
\newcommand{\Safe}{\textbf{Safe}}
\newcommand{\Unsafe}{\textbf{Unsafe}}
\newcommand{\Stuck}{\textbf{Stuck}}
\newcommand{\Refuted}{\textbf{Refuted}}

\begin{document}

\title{Decomposing Where IC3 Gets Stuck with LLM Agents for Hardware Model Checking}

\author{\IEEEauthorblockN{Hongtai Zhu, Runxuan Fang, Yechuan Xia, Jianshuo Xu, Jianwen Li, Geguang Pu}
\IEEEauthorblockA{East China Normal University, Shanghai, China\\
\{52265902021, 52285902031\}@stu.ecnu.edu.cn, jsxu@stu.ecnu.edu.cn, xiaozi465@163.com,\\
lijwen2748@gmail.com, ggpu@sei.ecnu.edu.cn}}

\maketitle

\begin{abstract}
IC3 often gets stuck at one frame.
We present CLAD (Checker Locates, Agent Decomposes), in which IC3 locates the proof gap where it gets stuck.
An LLM agent infers the design semantics from the RTL code and decomposes this proof gap into auxiliary properties.
These auxiliaries guide the search of IC3 so that it makes progress again.
In our experiments, CLAD formally proves all 66 properties of two RISC-V processors that the IC3 engine of the state-of-the-art model checker rIC3 cannot prove within 5~hours.
With proof reuse across properties, CLAD proves all 37 PicoRV32 properties with either GPT-6.1 Sol or DeepSeek-V4.1-Flash, taking 3.7 and 8.7~minutes per property on average, respectively.
\end{abstract}

\begin{IEEEkeywords}
Hardware model checking, IC3, large language models, formal verification
\end{IEEEkeywords}

\section{Introduction}
\label{sec:introduction}

\begin{figure*}[t]
  \centering
  \includegraphics[width=0.9\textwidth]{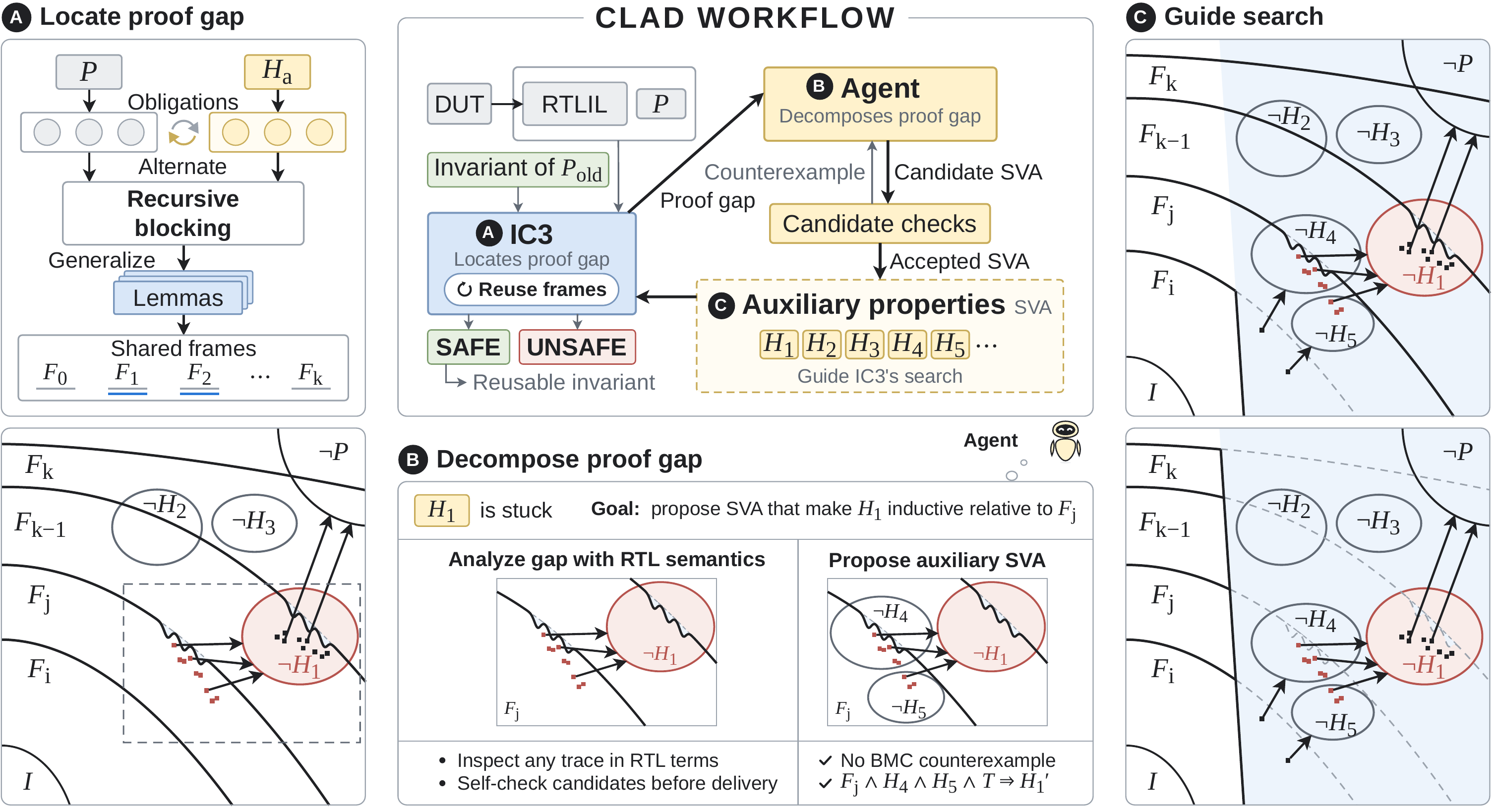}
  \caption{Overview of CLAD.
  (A)~IC3 with separate obligation queues for $P$ and the auxiliaries on shared frames (upper), and the auxiliary $H_1$ stuck at $F_j$ (lower).
  (B)~The agent decomposing the proof gap of $H_1$ at $F_j$ into $H_4$ and $H_5$.
  (C)~The lemmas learned for $H_4$ and $H_5$ in the lower frames (upper) and after propagation to~$F_k$ (lower).}
  \label{fig:main}
\end{figure*}

In hardware design verification, properties are written as assertions on the register-transfer level (RTL) code.
Model checking proves that these assertions hold in every reachable state.
State-of-the-art hardware model checkers, such as rIC3~\cite{su2025ric3}, use IC3~\cite{bradley2011ic3} as a core engine to prove such properties.
Processors are a prominent application of such proofs.

On processor properties, IC3 often gets stuck early in the search.
IC3 maintains a sequence of frames, in which the $i$-th frame over-approximates the states reachable within $i$ steps.
A counterexample to induction (CTI) is a state in a frame with a successor that violates the property.
IC3 blocks each CTI with a lemma generalized from that state.
We call the set of all CTIs at a frame, including those that IC3 has not found, the proof gap at that frame.
IC3 makes progress by excluding the proof gap with lemmas.
At the frame where it gets stuck, IC3 keeps blocking CTIs, but each lemma excludes a small part of the proof gap, so excluding all of it can take many lemmas.
We observe that the CTIs in the proof gap are inconsistent with design semantics that relate events many cycles apart.
Such semantics span several stages of instruction execution and are hard to capture with a lemma generalized from a single state~\cite{fan2026agenticic3,su2026cill}.
Section~\ref{sec:motivation} shows that IC3 gets stuck across a set of processor properties and examines the proof gap of one property.

Large language models (LLMs) can infer such design semantics from the RTL code~\cite{peled2026largelemmaminers,su2026cill,fan2026agenticic3,hu2026llm4pdr}.
Existing methods turn these semantics into lemmas during generalization~\cite{fan2026agenticic3} or into properties that strengthen the original property~\cite{peled2026largelemmaminers,su2026cill,hu2026llm4pdr}.
We ask when and how these semantics should guide the search of IC3 so that it completes proofs it cannot complete alone.

To answer this question, we present CLAD (Checker Locates, Agent Decomposes), in which an LLM agent turns the design semantics into auxiliary properties that guide the search of IC3 where it gets stuck.
IC3 locates the proof gap where it gets stuck and exposes it to the agent.
The agent decomposes the proof gap along the design semantics.
IC3 proves the auxiliaries together with the original property and also learns lemmas from the CTIs of the auxiliaries.
Once IC3 certifies the auxiliaries up to the frame where it gets stuck, they exclude the proof gap, so IC3 makes progress again.
Whenever IC3 gets stuck again, on the original property or on an auxiliary, this cycle repeats, as the workflow in Fig.~\ref{fig:main} shows.
An auxiliary may also be refuted, and the agent then corrects it.
Each time the agent revises the auxiliaries, IC3 resumes from its saved frames, which keep every lemma that it has learned.
Since IC3 learns every lemma and does not assume any auxiliary, every \Safe{} or \Unsafe{} result of CLAD holds for the original design, for any auxiliaries that the agent proposes.

We implement CLAD on rIC3-ic3, the IC3 engine of the state-of-the-art model checker rIC3, and evaluate it on 74 properties of two RISC-V processors, PicoRV32~\cite{picorv32} and the bit-serial SERV~\cite{serv}.
First, we evaluate whether CLAD completes proofs that rIC3-ic3 does not complete alone, with GPT-6.1 Sol~\cite{gpt61sol} and with the less capable model DeepSeek-V4.1-Flash~\cite{deepseekv41flash}.
We also compare its time and cost with the existing LLM-based method CIll~\cite{su2026cill}.
Second, we examine whether decomposing the proof gap lets IC3 make progress where it gets stuck, including an ablation in which the agent writes auxiliaries without feedback on where IC3 gets stuck.
Third, we measure how much time and cost CLAD saves with proof reuse, in which the next property of a design starts from the invariant of a completed proof.

Our contributions are as follows.
\begin{itemize}
\item
We modify IC3 to keep separate obligation queues for the original property and the auxiliary properties and to alternate between them.
With these queues, auxiliary properties guide the search of IC3 together with the original property.
IC3 also locates the proof gap where it gets stuck, on the original property or on an auxiliary.
\item
We propose CLAD, in which an LLM agent decomposes the proof gap where IC3 gets stuck into auxiliary properties that guide its search.
The agent revises the auxiliaries whenever IC3 gets stuck again.
Every \Safe{} or \Unsafe{} result of CLAD holds for the original design, for any auxiliaries that the agent proposes.
\item
With GPT-6.1 Sol, CLAD formally proves all 66 properties of PicoRV32 and the bit-serial SERV that its IC3 engine rIC3-ic3 alone cannot prove within 5~hours.
With the less capable model DeepSeek-V4.1-Flash, CLAD proves all 37 PicoRV32 properties, whereas CIll proves none with the same model.
With proof reuse, CLAD takes 3.7 and 8.7~minutes per PicoRV32 property on average with the two models, respectively.
\end{itemize}

\section{Preliminaries}
\label{sec:preliminaries}

\subsection{Hardware Safety Verification}
\label{sec:prelim-hsv}

The properties of a design under verification (DUT) are commonly written in its RTL code as SystemVerilog Assertions (SVA).
In SVA, an assertion states a property to be checked, and an assumption restricts the behaviors that the model checker considers.
A design usually has many assertions, and model checking proves one of them at a time as the property $P$.
For example, RISC-V Formal~\cite{riscvformal} is a framework that checks whether a RISC-V processor executes each instruction as the ISA specification defines.
It provides one such assertion for each instruction of the ISA.
Assertions written to help prove $P$ are called auxiliary properties, or auxiliaries for short.

Yosys~\cite{wolf2013yosys} synthesizes the RTL code with its assertions and assumptions into RTLIL, the intermediate representation of Yosys.
It then exports a bit-level circuit model from RTLIL.
We view this circuit model as a transition system $(V, I, T)$, where $V$ is the set of Boolean state variables, one for each register bit.
A state is an assignment to $V$, and a predicate over $V$ denotes the set of states that satisfy it.
A cube is a conjunction of literals, each a state variable or its negation.
A clause is a disjunction of literals, so the negation of a cube is a clause.
For a predicate $\varphi$, $\varphi'$ denotes $\varphi$ over the next-state variables $V'$.
The predicate $I(V)$ defines the initial states.
The transition relation $T(V, V')$ relates each state to its successors, the states that it reaches in one step under some input.
The assumptions of the design are conjoined with $T$.

Model checking decides whether $P$ holds in every reachable state.
The property $P$ and each auxiliary $H_a$ are predicates over $V$.
A state is reachable within $n$ steps if at most $n$ transitions lead to it from an initial state, and it is reachable if this holds for some $n$.
We say that $P$ is \Safe{} if every reachable state satisfies it.
Otherwise, $P$ is \Unsafe{}, and a counterexample trace leads from an initial state through successors to a state that violates $P$.
An auxiliary is refuted when a counterexample trace leads to a state that violates it.
Bounded model checking (BMC)~\cite{biere1999bmc} searches for counterexample traces with at most $n$ transitions.
If BMC finds none, states reachable in more than $n$ steps may still violate $P$.
A predicate $J$ is an inductive invariant if $I \Rightarrow J$ and $J \land T \Rightarrow J'$.
An inductive invariant $J$ with $J \Rightarrow P$ proves that $P$ is \Safe{}, because $J$ holds in every reachable state.

\subsection{IC3}
\label{sec:prelim-ic3}

\begin{algorithm}[!tp]
\caption{IC3}
\label{alg:ic3}
\footnotesize
\begin{algorithmic}[1]
\STATE \textbf{Function} \textsc{IC3}$(I,T,P)$
\STATE Initial checks
\STATE $F_0\gets I$; $F_1\gets P$; $k\gets1$; $Q\gets\emptyset$
\WHILE{$\nexists h:\ 1\le h<k\land F_h=F_{h+1}$}
  \IF[Process a pending obligation]{$Q\ne\emptyset$}
    \STATE $\pi\gets\BlockOne(Q)$
    \STATE \textbf{if} $\pi\ne\bot$ \textbf{then return} \Unsafe
  \ELSE[Check the frontier]
    \STATE $(s,c)\gets\Sat(F_k\land T\land\neg P')$
    \IF{$s=\mathrm{SAT}$}
      \STATE $\Enqueue(Q,(c,k,P))$
    \ELSE[UNSAT advances the frontier]
      \STATE $k\gets k+1$; $\AddLemma(P,k)$; $\Propagate()$
    \ENDIF
  \ENDIF
\ENDWHILE
\RETURN \Safe
\STATE \textbf{End Function}
\end{algorithmic}
\end{algorithm}

IC3~\cite{bradley2011ic3,een2011pdr} incrementally constructs an inductive invariant that implies $P$.
To construct this invariant, IC3 maintains a sequence of frames $F_0 = I, F_1, \ldots, F_k$, and the last frame $F_k$ is called the frontier.
Each $F_i$ with $i \ge 1$ conjoins $P$ with clauses over $V$, called lemmas.
Adding a lemma to a frame strengthens it by excluding the states that violate the lemma.
For $0 \le i < k$, the frames satisfy $F_i \Rightarrow F_{i+1}$ and $F_i \land T \Rightarrow F_{i+1}'$, so each frame $F_i$ over-approximates the states reachable within $i$ steps.
A predicate $\varphi$ is inductive relative to a frame $F_i$ if $I \Rightarrow \varphi$ and $F_i \land \varphi \land T \Rightarrow \varphi'$.
IC3 adds a lemma or $P$ to $F_{i+1}$ after it is inductive relative to $F_i$, so the frames keep these conditions.
A property that IC3 proves, such as $P$, is called a proof target, or target for short.
IC3 certifies a target $X$ up to $F_i$ when it has added $X$ to $F_1, \ldots, F_i$, each after $X$ is inductive relative to the frame below it.
For a target $X$ with $F_i \Rightarrow X$, a state in $F_i$ with a successor that violates $X$ is a CTI of $X$ at $F_i$.
The proof gap of $X$ at $F_i$ is the set of all CTIs of $X$ at $F_i$, so $X$ is inductive relative to $F_i$ exactly when this proof gap is empty.
Once IC3 certifies an auxiliary up to $F_i$, it excludes the CTIs in the proof gap that violate it, and we say that the auxiliary covers these CTIs.
A proof gap is decomposed into auxiliaries when each auxiliary covers part of it and together they cover all of it.

Alg.~\ref{alg:ic3} shows standard IC3, which has the single target $P$ and checks it at the frontier.
Line~2 checks $I \Rightarrow P$ and $I \land T \Rightarrow P'$ and returns \Unsafe{} if either fails.
When the queue $Q$ is empty, line~9 checks $P$ with the SAT call $\Sat(F_k \land T \land \neg P')$.
This call returns whether the formula is satisfiable and, if it is, a cube $c$ over $V$ from a satisfying assignment.
Line~11 enqueues the proof obligation $(c, k, P)$ to block $c$ at $F_k$.
Each call of $\BlockOne(Q)$ in line~6 processes one obligation, the one $(c, i, P)$ at the lowest frame in $Q$.
To block $c$, $\BlockOne$ checks whether $\neg c$ is inductive relative to $F_{i-1}$.
When $\neg c$ is not inductive relative to $F_{i-1}$, a predecessor of $c$ in $F_{i-1}$ becomes a new obligation.
An obligation that reaches $F_0 = I$ yields a counterexample trace, for which line~7 returns \Unsafe{}.
When $\neg c$ is inductive relative to $F_{i-1}$, IC3 generalizes $c$ to a cube $g$ such that $\neg g$ remains inductive relative to $F_{i-1}$~\cite{bradley2011ic3,hassan2013ctg}, and it adds the lemma $\neg g$ to $F_1, \ldots, F_i$.
The search of IC3 creates and processes obligations and learns lemmas from them.
Since every lemma is generalized from a CTI of the target or from a predecessor of such a CTI, the target determines the states from which IC3 learns lemmas.
The target thus directs the search, which makes IC3 property directed.
A target is stuck at a frame when IC3 keeps searching for it, but its proof gap at that frame does not become empty.
Once the lemmas exclude the proof gap of $P$ at $F_k$, line~13 advances the frontier to $F_{k+1}$ and adds $P$ to it with $\AddLemma$.
IC3 makes progress when line~13 advances the frontier.
Line~13 then calls $\Propagate$, which adds a lemma $\neg g$ of $F_i$ to $F_{i+1}$ when $\neg g$ is inductive relative to $F_i$.
Line~4 ends the loop when propagation makes $F_h = F_{h+1}$ for some $1 \le h < k$.
Such an $F_h$ is an inductive invariant $J$ that proves $P$ \Safe{}.

\section{Motivation}
\label{sec:motivation}

\begin{figure}[t]
  \centering
  \begin{tabular}{@{}c@{}c@{}}
  \includegraphics[width=0.469\columnwidth]{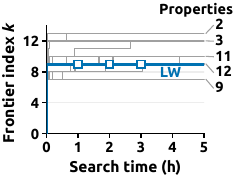} &
  \includegraphics[width=0.531\columnwidth]{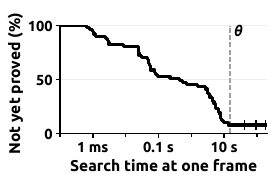} \\
  \footnotesize (a) & \footnotesize (b)
  \end{tabular}
  \caption{(a) Frontier index of rIC3-ic3 during 5-hour runs on the 37 PicoRV32 properties, with the number of properties that end at each index on the right.
  (b) Fraction of the frames relative to which $P$ is not yet inductive after a given search time at the frame.
  The line $\theta$ marks the threshold of CLAD.}
  \label{fig:depth}
\end{figure}

On processor properties, IC3 often gets stuck at one frame early in the search.
Fig.~\ref{fig:depth}a shows how the frontier index $k$ of rIC3-ic3 grows during a 5-hour run on each of the 37 PicoRV32 properties.
The median property spends 99.9\% of its search time at its final frontier.
During this time, $P$ is stuck at its final frontier.
We use the property of the load-word instruction LW, highlighted in Fig.~\ref{fig:depth}a, as a running example.
On LW, rIC3-ic3 reaches the frontier $F_9$ in about 2~seconds and stays there for the rest of the 5~hours.

The search time of IC3 identifies where it gets stuck.
Fig.~\ref{fig:depth}b shows the search time that IC3 spends on $P$ at one frame until $P$ becomes inductive relative to that frame, collected from our iterative experiments.
At 92\% of the frames, $P$ becomes inductive relative to the frame within 13.1~seconds, and at the others, $P$ stays stuck much longer.
A threshold on the search time thus separates the frames at which $P$ stays stuck from the others.
In the lower panel of Fig.~\ref{fig:main}A, the auxiliary $H_1$ is stuck at a frame $F_j$, and $\neg H_1$ contains CTIs of $P$ at the frontier $F_k$.

IC3 stays stuck because each lemma excludes a small part of the proof gap.
In Fig.~\ref{fig:main}A, IC3 keeps blocking CTIs of $H_1$ at $F_j$, but each lemma excludes a small cube around its CTI, shown as a notch on the boundary of $F_j$.
On LW, the proof gap of $P$ at $F_9$ contains states whose successors retire an LW instruction with a wrong memory address.
These states are inconsistent with the design semantics, under which the address equals the source operand plus the immediate at each of the four execution stages.
Over the bit-level state variables, such an addition of multi-bit values can require many clauses to express~\cite{su2026cill,fan2026agenticic3}, so excluding the proof gap with small cubes can take many lemmas.

An LLM agent can decompose the proof gap along the design semantics.
The agent infers these semantics from the RTL code and writes them as auxiliary properties, one for each stage.
Each auxiliary covers part of the proof gap, and together they cover all of it.
In Fig.~\ref{fig:main}B, the agent decomposes the proof gap of $H_1$ at $F_j$ into $H_4$ and $H_5$ in this way.
On LW, one auxiliary states that when the data request is issued, the address sent to the bus equals the source operand plus the immediate.

The auxiliaries guide the search of IC3 so that it learns lemmas that exclude the proof gap.
IC3 proves $H_4$ and $H_5$ as new proof targets from $F_1$ upward.
It learns lemmas from the CTIs of $H_4$ and $H_5$ and from their predecessors, and it blocks these CTIs at low frames, such as $F_i$ below $F_j$.
Since $F_{i-1} \Rightarrow F_{j-1}$, IC3 can generalize a CTI at $F_i$ into a lemma that excludes more states than a lemma generalized at $F_j$.
In the upper panel of Fig.~\ref{fig:main}C, the lemmas learned for $H_4$ and $H_5$ are in $F_1, \ldots, F_i$ and together block the blue region, which contains the proof gap of $H_1$.
In the lower panel, propagation has added these lemmas up to $F_k$.
After propagation, these lemmas exclude the proof gaps of $H_1$ at $F_j$ and of $P$ at $F_k$, so IC3 makes progress.

To work in this way, CLAD must prove auxiliaries alongside $P$, locate where IC3 gets stuck, have the agent decompose the proof gap, and resume IC3 from its saved frames after each revision.

\section{The CLAD Framework}
\label{sec:framework}

\subsection{Proving Auxiliaries Alongside \texorpdfstring{$P$}{P}}
\label{sec:fw-aux}

\begin{algorithm}[!tp]
\caption{IC3 in CLAD}
\label{alg:clad-ic3}
\footnotesize
\begin{algorithmic}[1]
\STATE \textbf{Function} \textsc{IC3}$(I,T,P,\Hset,\Sigma,\theta)$
\STATE Restore $(\Fset,k,\ell)$ from $\Sigma$, or set $F_0\gets I$ and $k\gets1$
\STATE Initial checks
\STATE $Q_P,Q_{\Hset}\gets\emptyset$; $w(X)\gets0$ for every target $X$
\LOOP
  \FOR{$Q=Q_P,Q_{\Hset}$, in order}
    \STATE \textbf{if} $\exists h:\ 1\le h<k\land F_h=F_{h+1}$ \textbf{then return} \Safe
    \STATE $G\gets$ lowest-level $H_a$ with $\ell(H_a)<k$, or $P$ if none
    \IF{$w(P)\ge\theta\land w(G)\ge\theta\land{}$$P$ is not inductive relative to $F_k$}
      \STATE \textbf{if} $G$ is not inductive relative to $F_{\ell(G)}$ \textbf{then return} \Stuck$(G,\ell(G),c_G)$
      \STATE $\Certify(G)$; \textbf{break}
    \ENDIF
    \IF{$Q\ne\emptyset$}
      \STATE $\pi\gets\BlockOne(Q)$, charged to the target of the obligation
      \STATE \textbf{if} $\pi\ne\bot$ \textbf{then return} \Unsafe{} or \Refuted{} by that target
    \ELSE
      \STATE \textbf{if} $Q=Q_P$ \textbf{then} $X\gets P$ \textbf{else} $X\gets G$
      \STATE $(s,c)\gets\Sat(F_{\ell(X)}\land T\land\neg X')$, charged to $X$
      \STATE \textbf{if} $s=\mathrm{SAT}$ \textbf{then} $\Enqueue(Q,(c,\ell(X),X))$
      \STATE \textbf{else} $\Certify(X)$; \textbf{if} $X=P$ \textbf{then break}
    \ENDIF
  \ENDFOR
\ENDLOOP
\STATE \textbf{End Function}
\end{algorithmic}
\end{algorithm}

In CLAD, $P$ and the set $\Hset$ of auxiliaries are proof targets on the shared frames $\Fset$.
The largest $i$ up to which IC3 certifies a target $X$ is the certified level $\ell(X)$ of $X$, where $\ell(P)$ is the frontier index $k$.
Alg.~\ref{alg:clad-ic3} shows IC3 in CLAD, which returns \Safe{} or \Unsafe{} for $P$, \Stuck{} for a stuck target, or \Refuted{} for an auxiliary.
Line~3 checks $I \Rightarrow X$ and $I \land T \Rightarrow X'$ for each new target $X$.
The new targets are all targets in a fresh run and, after a revision, each auxiliary whose circuit or whose read auxiliaries change.
If $X$ fails a check, IC3 returns \Unsafe{} for $P$ and \Refuted{} for an auxiliary, and otherwise $X$ enters $F_1$ with certified level~1.

IC3 keeps two obligation queues $Q_P$ and $Q_{\Hset}$ so that the search for $P$ does not wait for the auxiliaries.
$\BlockOne$ processes the obligation at the lowest frame first.
In a single queue, the obligations of the auxiliaries with certified levels below $k$ would therefore precede those of $P$, and the search for $P$ would wait until these auxiliaries are certified up to $F_k$.
Line~6 alternates between the two queues, so IC3 can advance the frontier while the certified level of an auxiliary is below $k$.

Each queue runs the loop of Alg.~\ref{alg:ic3} on its own target, so IC3 learns all lemmas with the blocking and generalization of Alg.~\ref{alg:ic3}.
Lines~7 and~12--19 follow lines~4--13 of Alg.~\ref{alg:ic3}, and line~13 processes an obligation with the same $\BlockOne$.
Each obligation records the target of the SAT call from which it derives, so line~14 returns \Unsafe{} or \Refuted{} by that target.
Line~16 selects $P$ as the target of $Q_P$ and $G$ as the target of $Q_{\Hset}$, where line~8 sets $G$ to the auxiliary with the lowest certified level below $k$, or $P$ if there is none.
IC3 usually certifies the easy auxiliaries up to $F_k$ first, so the auxiliary with the lowest certified level is often the hardest one that remains.
Line~17 checks the selected target $X$ at $F_{\ell(X)}$ in place of $P$ at $F_k$, and line~18 enqueues each CTI of $X$ in the queue that selected $X$.
Where Alg.~\ref{alg:ic3} advances the frontier, line~19 calls $\Certify(X)$, which increases $\ell(X)$ by one and adds $X$ to $F_{\ell(X)}$, and for $X = P$, it also propagates lemmas.

\subsection{Locating Where IC3 Gets Stuck}
\label{sec:fw-locate}
To detect when a target $X$ is stuck at $F_{\ell(X)}$, IC3 measures the search effort $w(X)$ of $X$, the seconds that IC3 has spent on the SAT calls and obligations of $X$ since $X$ reached its current certified level.
Lines~13 and~17 add the time of each call to the search effort of its target.
While the candidate stuck target $G$ is stuck, $P$ can still become inductive relative to $F_k$, so line~9 requires that both $w(P)$ and $w(G)$ reach a threshold $\theta$.
The lemmas learned for one target can exclude the proof gap of the other, so lines~9 and~10 then recheck whether $P$ is inductive relative to $F_k$ and $G$ relative to $F_{\ell(G)}$ on the current frames.
If $P$ is inductive relative to $F_k$, the search continues, and if $P$ is not but $G$ is, line~11 certifies $G$.
If neither is, line~10 returns $\Stuck(G, \ell(G), c_G)$, which locates where IC3 gets stuck: the stuck target $G$, the frame $F_{\ell(G)}$, and a CTI $c_G$ in the proof gap of $G$ at that frame.
We call $\ell(G)$ the stuck level of $G$.

We choose $\theta$ to minimize the expected time that CLAD spends on a target at one certified level.
Calling the agent too early wastes an agent revision, and calling it too late wastes search effort.
Let $C$ be the time of one agent revision, and let $D$ be the search effort that IC3 needs to certify a target at the next level by itself.
We assume that IC3 certifies the target at the next level after one revision.
With a threshold $\tau$, the target then takes $D$ if IC3 certifies it within $\tau$, and $\tau + C$ otherwise.
We take the $\tau$ that minimizes the expected time $\mathbb{E}[\min(D, \tau)] + C \Pr(D > \tau)$.
In standard IC3, where $P$ is the single target, the search effort of $P$ at one frame is the search time in Fig.~\ref{fig:depth}b, so we estimate the distribution of $D$ from these search times and set $\theta$ to this $\tau$ rounded up to a multiple of 5~seconds.

\subsection{Revising the Auxiliaries}
\label{sec:fw-agent}

For $\Stuck(G, j, c_G)$ with $j = \ell(G)$, the agent revises the auxiliaries, adding, modifying, or withdrawing them, to decompose the proof gap of $G$ at $F_j$.
It receives $G$, $j$, the CTI $c_G$ mapped to RTL signal names, and the RTL code.
The revised set $\Hset$ must cover this proof gap:
\begin{equation}
F_j \land \bigwedge_{H_a \in \Hset} H_a \land T \Rightarrow G'.
\label{eq:local-support}
\end{equation}
The agent writes each auxiliary as an SVA assertion.

Each revision must pass the candidate checks before IC3 resumes.
To reject auxiliaries before IC3 refutes them, the candidate checks require that BMC finds no counterexample to the revised auxiliaries within a bound.
The revised auxiliaries must also hold on the counterexample traces found so far, including the traces that refuted earlier auxiliaries.
To ensure that the revised auxiliaries cover the proof gap of $G$ at $F_j$, the candidate checks also require Formula~\eqref{eq:local-support}.
When Formula~\eqref{eq:local-support} fails, the candidate checks return a CTI of $G$ at $F_j$ that satisfies all revised auxiliaries, so the agent sees the proof gap one CTI at a time until the auxiliaries cover it.
Before it returns the revised auxiliaries, the agent can inspect traces mapped to RTL signal names and run the candidate checks itself, as the lower part of Fig.~\ref{fig:main}B shows.
To keep the agent from cycling between withdrawing and restoring the same auxiliaries, a revision that withdraws an unrefuted auxiliary must satisfy Formula~\eqref{eq:local-support} again for each stuck target whose proof gap this auxiliary was introduced to cover.
The candidate checks also reject an auxiliary that drives a signal of the DUT, changes an initial value, or adds an assumption, and the agent has read-only access to the DUT and $P$.
For \Refuted{}, the agent receives the refuted auxiliary and the counterexample trace mapped to RTL signal names and corrects the auxiliary.

\subsection{Resuming from the Saved Frames}
\label{sec:fw-resume}
After each revision, IC3 resumes from its saved proof context $\Sigma = (\Fset, k, \ell)$, which consists of the frames, the frontier index, and the certified levels, so it keeps the lemmas that it has learned.
To keep the saved lemmas over the same state variables across revisions, CLAD synthesizes the DUT with all assertions and assumptions of the design into RTLIL once and freezes the resulting circuit model.
The frozen model keeps the named signals of the RTL code for later auxiliaries to read, and each of its state variables has a fixed identity.
CLAD synthesizes each new or modified auxiliary separately, connects it to the signals of the frozen model that it reads, and adds it to the model, so the initial states and the transitions of the DUT stay the same across revisions.
After the revision, IC3 maps the saved lemmas to this model through the fixed identities, and line~2 of Alg.~\ref{alg:clad-ic3} restores $\Sigma$.
Line~4 empties the queues and resets the search effort to zero, so every target needs at least $\theta$ of search effort before the next \Stuck{}.

An auxiliary keeps its certified level when its circuit and the auxiliaries that it reads are unchanged, and the other auxiliaries are new targets.
A refuted or withdrawn auxiliary and the old version of a modified auxiliary leave the targets.
Their circuits stay in the model, so the saved lemmas that refer to their signals keep their meaning.
The lemmas learned for them stay in the frames that $P$ shares, where they keep constraining the search for $P$.

\subsection{Proof Reuse Across Properties}
\label{sec:fw-reuse}
CLAD reuses the inductive invariant of a proved property for the next property of the same design, as in multi-property verification~\cite{goldberg2018multiproperty,das2025sisco}.
After a \Safe{} result, the frame $F_h$ with $F_h = F_{h+1}$ is the inductive invariant $J$ that IC3 has constructed for $P$, and $J$ holds in every reachable state of the design.
The next run starts from the frozen model, which already contains all assertions and assumptions of the design, so switching to the next property changes which assertion is $P$ and keeps $I$ and $T$ unchanged.
IC3 adds $J$ to every frame above $F_0$, including the frames that it creates later, so the clauses of $J$ serve as lemmas for the next property.
The next run also starts from the auxiliaries of the previous run.
A previous auxiliary leaves the targets when $J$ subsumes it.
Since $J$ is in every frame, the invariant that proves the next property includes $J$, and CLAD reuses this invariant for the property after it.

\subsection{Correctness}
\label{sec:fw-correctness}
CLAD guarantees that every \Safe{} or \Unsafe{} result holds for the original design and $P$, for any auxiliaries that the agent proposes.
On the final model, which contains the circuits of all auxiliaries, a \Safe{} result holds when the frames keep the conditions of Section~\ref{sec:prelim-ic3}.
IC3 adds an auxiliary to $F_1$ after the initial checks and to $F_{i+1}$ after it is inductive relative to $F_i$, so the frames keep these conditions whether or not the auxiliary holds in every reachable state.
Revisions keep the initial states and the transitions of the DUT and the circuits that the saved lemmas refer to, so the restored frames also keep these conditions.
A reused invariant $J$ satisfies $I \Rightarrow J$ and $J \land T \Rightarrow J'$, so the frames with $J$ also keep them.
The candidate checks ensure that the auxiliaries read the DUT without changing it, so a \Safe{} result on the final model also holds on the original design.
An \Unsafe{} result yields a counterexample trace to $P$ on the final model, and this trace projects to one of the original design.
CLAD also checks each final certificate, an inductive invariant or a counterexample trace, independently on a model with the DUT and $P$.

\section{Evaluation}
\label{sec:evaluation}

\subsection{Experimental Setup}
\label{sec:eval-setup}

We evaluate CLAD on two RISC-V processors, PicoRV32~\cite{picorv32} and the bit-serial SERV~\cite{serv}.
For each processor, we use the 37 instruction checks that RISC-V Formal~\cite{riscvformal} provides for the base integer instruction set RV32I, in which the property compares the memory address with the ISA specification for a load or store and the written register value and the next program counter for any other instruction.
As in the benchmark of CIll~\cite{su2026cill}, we leave out the other properties and assertions of RISC-V Formal, because rIC3 proves them.
We also evaluate CLAD on all four properties that Agentic-IC3~\cite{fan2026agenticic3} reports as timeouts, namely MUL, SUB, and REG of PicoRV32 and ADD of SERV.

We implement CLAD by modifying rIC3-ic3, the IC3 engine of the state-of-the-art model checker rIC3~\cite{su2025ric3}.
CLAD uses $\theta = 15$~seconds and a BMC bound of 14 for all properties.
We compare CLAD with three existing methods, rIC3-ic3, Agentic-IC3, and CIll, and with the ablation Initial-only (IO).
Agentic-IC3 is not open source, so we take its results from its paper.
We run CIll with its original prompts and checks.
In IO, the agent writes auxiliaries once before the search, and rIC3-ic3 proves them together with $P$.
On PicoRV32, the LLM-based methods that we run use GPT-6.1 Sol (Sol)~\cite{gpt61sol} or the less capable open-weight model DeepSeek-V4.1-Flash (DS)~\cite{deepseekv41flash}.
Sol runs with xhigh reasoning effort through Codex~\cite{codex}, and DS with high reasoning effort through Claude Code~\cite{claudecode}.
On SERV, we run rIC3-ic3 and CLAD with Sol.
We also run CLAD with proof reuse (+R) on PicoRV32.
In +R, the properties run in the lexicographic order of the instruction names, and each property after the first starts from the invariant of the previous proof.
We write a configuration as its method, model, and reuse, such as CLAD--DS+R.

Each configuration runs once on each property, with a budget of 5~hours for rIC3-ic3 and IO and 2~hours for CIll and CLAD.
Across the 185 runs of the five CLAD configurations, every run proves its property, so the results do not depend on a few favorable runs.
On the four properties of Agentic-IC3, CLAD follows the setting of that paper, with the alternative operations (ALTOPS) of RISC-V Formal enabled, GPT-5.6 Sol with medium reasoning effort, and a budget of 1~hour.
We check the inductive invariant of each \Safe{} result independently with Certifaiger~\cite{certifaiger}.
The time of a configuration is its wall-clock time from preparation to the end of the proof search, excluding the independent check of the final certificate.
The cost is the API price of the recorded tokens, with the peak-hour price for DS.
To keep the agents from retrieving published auxiliary assertions or proofs, all LLM-based methods that we run work in a Bubblewrap~\cite{bubblewrap} sandbox whose network access is limited to the model API.
All experiments run on Linux with Intel Xeon Gold 6132 CPUs and 96~GB of memory.
Our artifact will be made available upon publication.

We answer the following three research questions (RQs).

\textbf{RQ1 (Overall Effectiveness).}
Does CLAD prove properties that its IC3 engine does not prove alone, on processors of different microarchitectures and with a less capable model?
How do its time and cost compare with existing LLM-based methods?

\textbf{RQ2 (Decomposing Where IC3 Gets Stuck).}
Does decomposing the proof gap where IC3 gets stuck let IC3 certify the stuck target at the next level?

\textbf{RQ3 (Proof Reuse).}
How much does reusing completed proofs reduce the time and cost per property?

\begin{table}[t]
  \centering
  \caption{Results on the RV32I properties.
  Average and maximum times are over proved properties, and average agent calls and costs are over all 37.
  A dash marks an unavailable value, and bold marks the lowest value per model among configurations proving all 37.}
  \label{tab:main}
  \footnotesize
  \setlength{\tabcolsep}{4pt}
  \begin{tabular}{@{}lrrrrr@{}}
\toprule
& & Calls & Time (min) & Cost (\$) & Tokens (M) \\
Method & Proved & Avg & Avg / Max & Avg / Total & In / Out \\
\midrule
\multicolumn{6}{@{}l}{\textit{PicoRV32}} \\
rIC3-ic3 & 0/37 & -- & -- & -- & -- \\
CIll--Sol & 37/37 & -- & 39.9 / 72.8 & 3.5 / 128.0 & 391.7 / 1.1 \\
IO--Sol & 0/37 & -- & -- & 0.8 / 27.9 & 54.6 / 0.7 \\
CLAD--Sol & 37/37 & 3.2 & 14.0 / 19.8 & 1.3 / 46.7 & 115.2 / 0.8 \\
CLAD--Sol+R & 37/37 & \textbf{1.0} & \textbf{3.7} / \textbf{11.7} & \textbf{0.3} / \textbf{9.8} & \textbf{25.0} / \textbf{0.2} \\
CIll--DS & 0/37 & -- & -- & 0.4 / 15.3 & 895.3 / 7.1 \\
CLAD--DS & 37/37 & 6.4 & 43.9 / 75.5 & 0.8 / 28.2 & 1441.0 / 14.1 \\
CLAD--DS+R & 37/37 & \textbf{1.3} & \textbf{8.7} / \textbf{42.4} & \textbf{0.1} / \textbf{5.5} & \textbf{217.0} / \textbf{2.6} \\
\midrule
\multicolumn{6}{@{}l}{\textit{SERV}} \\
rIC3-ic3 & 8/37 & -- & 40.8 / 261.0 & -- & -- \\
CLAD--Sol & 37/37 & 1.1 & 10.5 / 50.6 & 0.5 / 17.9 & 40.8 / 0.3 \\
\bottomrule
\end{tabular}

\end{table}

\begin{figure}[t]
  \centering
  \begin{tabular}{@{}c@{}c@{}}
  \includegraphics[width=0.517\columnwidth]{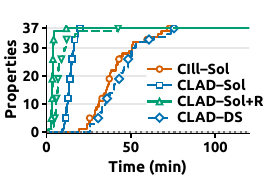} &
  \includegraphics[width=0.483\columnwidth]{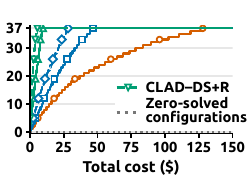} \\
  \footnotesize (a) & \footnotesize (b)
  \end{tabular}
  \caption{Proved PicoRV32 properties over (a) the time per property and (b) the total cost, where the costs are accumulated in ascending order of the cost per property.
  The dotted line at zero shows rIC3-ic3, IO--Sol, and CIll--DS.}
  \label{fig:efficiency}
\end{figure}

\subsection{Overall Effectiveness (RQ1)}
\label{sec:eval-rq1}

CLAD proves properties that its IC3 engine and Agentic-IC3 do not prove, on both PicoRV32 and the bit-serial SERV.
In Table~\ref{tab:main}, CLAD--Sol proves all 37 properties of each processor.
Within 5~hours, rIC3-ic3 proves none of the PicoRV32 properties and 8 of the SERV properties.
CLAD also proves three of the four properties that Agentic-IC3 reports as timeouts.
It proves SUB and REG of PicoRV32 in 13.7 and 32.1~minutes and ADD of SERV in 13.0~minutes.

With the less capable DS, CLAD still proves all 37 PicoRV32 properties, whereas CIll proves none.
In 34 runs of CIll--DS, the final auxiliaries together with $P$ are not inductive, and the other 3 runs reach the budget.
CLAD does not require the auxiliaries to form an inductive invariant with $P$, because IC3 learns the lemmas that the auxiliaries miss.

With Sol, CLAD proves the PicoRV32 properties faster and at a lower cost than CIll.
In Table~\ref{tab:main}, CLAD--Sol takes 14.0~minutes per property on average and \$46.7 in total, compared with 39.9~minutes and \$128.0 for CIll--Sol.
In Fig.~\ref{fig:efficiency}, the curve of CLAD--Sol lies to the left of that of CIll--Sol at every number of proved properties in both panels.

\begin{figure}[t]
  \centering
  \begin{tabular}{@{}c@{}c@{}}
  \includegraphics[width=0.493\columnwidth]{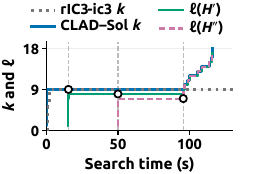} &
  \includegraphics[width=0.507\columnwidth]{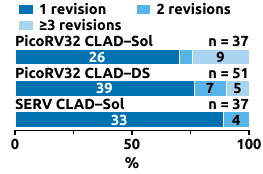} \\
  \footnotesize (a) & \footnotesize (b)
  \end{tabular}
  \caption{(a) On LW, frontier index $k$ of rIC3-ic3 and CLAD--Sol and certified levels $\ell$ of the auxiliaries $H'$ and $H''$ that get stuck at $F_8$ and $F_7$, over the search time without agent revisions.
  Circles mark \Stuck{} results, and dashed lines mark agent revisions.
  (b) \Stuck{} results of $P$ by the number of agent revisions until IC3 certifies $P$ at the next level.}
  \label{fig:mechanism}
\end{figure}

\subsection{Decomposing Where IC3 Gets Stuck (RQ2)}
\label{sec:eval-rq2}

On LW, decomposing the proof gap where IC3 gets stuck lets IC3 certify $P$ above level 9, whereas rIC3-ic3 stays at $F_9$ for 5~hours, as Fig.~\ref{fig:mechanism}a shows.
CLAD--Sol reports $P$ stuck at $F_9$, and the agent decomposes its proof gap into auxiliaries.
IC3 proves the auxiliaries from $F_1$, and two of them get stuck in turn at $F_8$ and $F_7$, where the agent decomposes their proof gaps.
Across the revisions, the frontier stays at $F_9$, which shows that IC3 resumes from its saved frames.
After the third revision, the certified levels of all three targets exceed their stuck levels, and the frontier index grows from 9 to 18 until the proof completes.

Across the runs of CLAD--Sol and CLAD--DS, decomposing the proof gap lets IC3 certify $P$ at the next level after each of the 125 \Stuck{} results of $P$, as Fig.~\ref{fig:mechanism}b shows.
Without decomposition, $P$ stays stuck at such frames much longer, as Fig.~\ref{fig:depth}b shows.
In 98 of them, IC3 certifies $P$ after one agent revision.
In 24 of the other 27, as on LW, the agent first decomposes the proof gaps of auxiliaries that get stuck, and in the remaining 3, it first corrects refuted auxiliaries.

Without feedback on where IC3 gets stuck, the auxiliaries that the agent writes once before the search complete no proof.
IO--Sol proves none of the 37 PicoRV32 properties, and each run reaches its budget although none of its auxiliaries is refuted.

\subsection{Proof Reuse (RQ3)}
\label{sec:eval-rq3}

Reusing completed proofs lowers the time and cost per property, as the +R rows of Table~\ref{tab:main} show.
With Sol, it lowers the average time per property by $3.8\times$ and the total cost by $4.8\times$, and with DS, it lowers both by $5.1\times$.
With +R, the agent is called 1.0 and 1.3 times per property on average with Sol and DS, compared with 3.2 and 6.4 times without reuse.
In Fig.~\ref{fig:efficiency}, the curves of CLAD--Sol+R and CLAD--DS+R lie to the left of those without reuse.

\subsection{Limitations}
\label{sec:eval-limitations}

On MUL, which CLAD does not prove, one SAT call of the candidate checks does not finish within the 1-hour budget.
CLAD changes the proof targets of IC3, but it does not make such SAT calls easier.

CLAD may also help IC3 on \Unsafe{} properties whose counterexamples BMC does not find.
We have found no benchmark with many such properties, so this remains open.

\section{Related Work}
\label{sec:related_work}

Several methods change how IC3 learns lemmas from proof obligations.
Agentic-IC3~\cite{fan2026agenticic3} and IC3Syn~\cite{cao2026ic3syn} call an LLM at the generalization or blocking steps of IC3 to propose lemmas for the current proof obligation.
IC3-Evolve~\cite{miao2026ic3evolve}, LeGend~\cite{miao2026legend}, and A-IC3~\cite{zhou2026aic3} improve the generalization of IC3 with LLMs or learning.
IC3 with Internal Signals~\cite{dureja2021internalsignals} and PdrER~\cite{luka2025pdrer} extend the signals that the lemmas of IC3 use.
In CLAD, IC3 keeps its generalization, and the agent changes the targets from which IC3 learns lemmas.

Other methods strengthen $P$ with auxiliary properties.
CIll~\cite{su2026cill} and LLM4PDR~\cite{hu2026llm4pdr} let an LLM write auxiliary properties outside the IC3 search, and they prove these properties in separate runs or restart the search after one is refuted.
Large Lemma Miners~\cite{peled2026largelemmaminers}, SLED-IFV~\cite{dai2026sledifv}, and Lemur~\cite{wu2024lemur} let an LLM propose lemmas, proof decompositions, or subgoals that a solver checks.
Without LLMs, speculation~\cite{brayton2012speculation}, Case et al.~\cite{case2007invariants}, ic3-sim~\cite{seufert2026ic3sim}, and Guarded Equivalence Predicates~\cite{dai2026guardedequivalence} prove signal relations found by simulation or from CTIs as additional proof targets or obligations.
In CLAD, the agent writes auxiliaries for the proof gap where IC3 gets stuck, and IC3 proves them together with $P$ in one search.

Other methods reuse earlier proofs.
Goldberg et al.~\cite{goldberg2018multiproperty} and SISCO~\cite{das2025sisco} reuse the invariants of proved properties to verify the other properties of the same design.
Chockler et al.~\cite{chockler2011incremental}, FuseIC3~\cite{dureja2017fuseic3}, and IPDR~\cite{blankestijn2023ipdr} reuse the frames of earlier IC3 runs after the design changes and adapt them to the changed design.
In CLAD, an agent revision keeps the DUT unchanged, so IC3 resumes from its saved frames without adapting them.

To our knowledge, CLAD is the first method in which an LLM agent decomposes the proof gap where IC3 gets stuck into auxiliary properties that guide its search.

\section{Conclusion}
\label{sec:conclusion}

We propose CLAD, in which an LLM agent decomposes the proof gap where IC3 gets stuck into auxiliary properties, and IC3 proves them together with $P$ in one search.
With GPT-6.1 Sol, CLAD proves all 66 properties of two RISC-V processors that rIC3-ic3 cannot prove within 5~hours.
With the less capable model DeepSeek-V4.1-Flash, CLAD still proves all 37 PicoRV32 properties, whereas CIll proves none with the same model.
Future work will combine CLAD with stronger SAT backends and word-level model checking and evaluate it on \Unsafe{} properties.

\clearpage
\bibliographystyle{IEEEtran}
\bibliography{references}

\end{document}